\documentclass[11pt]{article}
\usepackage[preprint]{acl}
\usepackage{times}
\usepackage{latexsym}
\usepackage[T1]{fontenc}
\usepackage[utf8]{inputenc}
\usepackage{microtype}
\usepackage{courier}
\usepackage{amsmath,amssymb,booktabs}
\usepackage{graphicx}
\usepackage{xcolor}
\newcommand{\method}{RV-WSP}
\newcommand{\base}{Qwen3.5-0.8B}
\newcommand{\smol}{SmolVLM-256M-Instruct}
\newcommand{\centerop}{\mathcal{C}}

\newcommand{\ok}{\textcolor{green!60!black}{$\checkmark$}}
\newcommand{\bad}{\textcolor{red}{$\times$}}
\newcommand{\papertitle}{RV-WSP: Forward-Only Weight Editing for Ten-Class Visual Recognition}
\title{\papertitle}
\author{Haonan Tong \quad Zheng Pan \\
  Amap, Alibaba}
\hypersetup{pdfauthor={Haonan Tong and Zheng Pan},pdfsubject={Forward-only weight editing for vision--language models},pdftitle={\papertitle}}
\begin{document}
\maketitle
\begin{abstract}
Can a vision--language model improve its responses on a ten-class recognition task by changing only the ten vocabulary rows that score the class answers? We study Regularized VLM Weight-Space Programming (\method{}), a family of supervised, forward-only edits that fit these rows from cached activations without backpropagating through the model. The routed variant fits a ridge update using label supervision and a masked view available only during fitting. The edited models generate freely from a single unmasked image. We refit per checkpoint and task using 640 labeled images per fit on SVHN, MNIST, Fashion-MNIST, and CIFAR-10, with \base{} and \smol{}. All six non-SVHN model--task averages improve over the base model. On the full SVHN test split, both Qwen fits improve; one SmolVLM fit improves and the other falls back to the base model. Rank-8 LoRA has higher accuracy on all eight main-table comparisons, though the gap is only 0.05 percentage points on Qwen CIFAR-10. On a separate 2,048-image CIFAR-10 batch, a variant that corrects class scores and conditionally repairs repeated outputs gains $+3.58$ percentage points over Qwen base (95\% CI $[+2.61,+4.59]$); the difference from same-batch LoRA is inconclusive ($+0.28$ points, 95\% CI $[-0.23,+0.81]$). The four final fits match the base model's item-by-item correctness on 128 held-out ChartQA questions. In a separate Qwen MNIST cost comparison, the single-view edit stores 22\,KB versus 5.42\,MB for LoRA and peaks at 2.25 versus 5.01\,GiB, but its construction is faster only when the protection cache is reused. A same-output rescoring check shows that answer prefixes can materially affect measured accuracy.
\end{abstract}

\section{Introduction}
\label{sec:intro}
A small instruction-tuned vision--language model asked a ten-class visual question can return a class name, a longer string, or a sentence. A wrong answer can therefore reflect a wrong class, a format mismatch, or a failure to stop. In contrast, CLIP-based classifiers and their cache-based adapters \citep{radfordclip,tipadapter}, as well as unsupervised meta-learning approaches to few-shot classification \citep{guan2025meta}, select from candidate categories without generating a complete answer. When each class decision is represented by one vocabulary token at a known answer position, ten rows of the vocabulary projection determine the relative scores of the candidate classes at that position. \textbf{How much can refitting just those rows improve complete answers, at what cost, and where does the repair stop?}

Prompt-side adaptation can change predictions without changing model weights; Bayesian in-context learning, for example, selects and reweights label rules for information extraction \citep{liu2026bcl}. Intrinsic-entropy analysis also relates optimal context length to the amount of language-model training data \citep{shi2026intrinsic}. Parameter-efficient fine-tuning \citep{adapters,lora} reduces the number of trainable parameters but still requires backpropagation. We examine \method{}, an editor for settings with white-box access to weights and forward activations but no gradient path through the model. Its routed variant uses label supervision and transfers score changes from a masked view when that view improves the margin of the correct class. A protected fit limits changes along directions used at other answer positions, and a development gate falls back to the original model if a candidate does not qualify. At inference, the model uses its original decoder on one unmasked image. Full-response accuracy consequently tests both the chosen class and the generated format, including termination.

We evaluate \method{} on two small vision--language checkpoints and four tasks: reading the central digit of a street-number crop (SVHN), reading a handwritten digit (MNIST), identifying a clothing category (Fashion-MNIST), and identifying an object category (CIFAR-10). Each fit uses 640 labeled images and a separate 200-image development set. All variants use forward activations and edit only the ten class rows, but their fitting targets and the location of the edit differ. Table~\ref{tab:main} identifies the model--task comparisons, including the Qwen CIFAR-10 score-correction variant and the SmolVLM MNIST single-view fit, against the unedited checkpoints and same-data rank-8 LoRA.

All six non-SVHN model--task averages improve over base. SVHN is reported separately for each of two fits: both Qwen edits improve, whereas SmolVLM improves on one fit and returns the unedited model on the other. LoRA leads in the main table, with a 0.05-point advantage on Qwen CIFAR-10; the signed difference on a disjoint confirmation batch is $+0.28$ points in favor of the edit, with a 95\% interval of $[-0.23,+0.81]$. The comparison identifies a setting with a small measured gap, not an equivalence result. In a separate MNIST measurement, the edited rows take substantially less memory to construct and store than the LoRA adapter, but the timing comparison depends on whether the protection cache already exists.

We make three contributions.
\begin{itemize}
\item \textbf{Protected adaptation of native answer rows.} We fit ten rows from cached activations and deploy them without changing the model's inference procedure. In the routed variant, a masked view supplies a fitting target only when it improves the labeled class margin.
\item \textbf{Conditional repair of repeated answers.} When a candidate fails the deployment gate and introduces repetitions, we fit a post-answer correction to the existing rows, then reapply the same gate. The CIFAR-10 experiment shows where this changes deployment.
\item \textbf{Same-data evaluation of accuracy and cost.} We compare the edits with unedited checkpoints and rank-8 LoRA, separate the historical CIFAR-10 comparison from independent confirmation, and quantify how cache reuse and answer formatting change the interpretation of the results.
\end{itemize}

\section{Related Work}
\label{sec:related}
\paragraph{Reading class answers under an instruction.}
Scene text recognition combines character evidence across positions. Recurrent recognizers and language-aware decoders model dependencies within a transcription \citep{crnn,abinet,parseq}, while transformer recognizers learn a textual decoder from pretraining \citep{trocr}. Differences in training sets, character vocabularies, and evaluation protocols can change comparisons even within dedicated recognition systems \citep{scenetext}. In visual question answering, scene-text benchmarks ask about words in a larger image \citep{textvqa,stvqa}, and document and chart questions additionally require choosing which visible value answers the question \citep{docvqa,chartqa}. Instruction tuning on text-rich images provides supervision for these behaviors \citep{donut,pix2struct,llavar}, and OCRBench evaluates recognition alongside several downstream uses of text \citep{ocrbench}. Motion-language instruction tuning extends the interface to individual motion and multi-person interactions \citep{li2025human,li2026multiple}. Output protocols also vary: CPSeg matches image pixels to language prompts for segmentation \citep{li2024image}, while CountLLM is trained to emit counts in a standardized format \citep{yao2025countllm}. Studies of VQA priors use controlled changes to images or answer distributions to test the use of visual evidence \citep{vqa2,vqaassume}. Instructed image--text models must additionally choose their own output length and format \citep{llava,qwen2vl,qwen25vl}, so a complete answer scores both which class was selected and how the response terminated. Our primary metric evaluates the complete response. Prefix-normalized rescoring of the same outputs provides a separate diagnostic of how much strict scoring depends on format.

\paragraph{Forward-only adaptation and weight editing.}
Distillation and privileged-information learning alter fitting signals without adding test-time inputs \citep{vapnik,distill,privileged}, whereas guided visual search and contrastive decoding compare views at inference \citep{vstar,vcd}. Parameter-efficient tuning trains bottlenecks, biases, or low-rank factors \citep{adapters,bitfit,lora,dora}; zeroth-order tuning estimates updates from forward evaluations \citep{mezo}. Other methods learn to synthesize weights from optimization trajectories or to predict stochastic weight updates \citep{guan2026weightgeneration,guan2025lohp}. We instead solve a task-specific ridge or multinomial fit on cached activations without checkpoint backpropagation. Attention-consistency analysis uses internal attention to attribute predictions rather than change them \citep{lan-etal-2025-attention}. With tied weights, an edited row also changes the next input embedding when that token is generated \citep{press,inan}. Knowledge editing learns update rules \citep{ke,mend}, writes factual associations into weights \citep{rome,memit}, or routes queries to external memories \citep{serac}. Multimodal benchmarks test edit reliability and locality \citep{mmedit,vlkeb}; ripple effects and null-space constraints motivate examining collateral changes \citep{ripple,alphaedit}. Unlike language-model-authored weight edits \citep{takehi2026weightspace}, we fit updates to ten native answer rows numerically. The target is model behavior, not visual content as in diffusion-guidance control or prompt-driven edits of a 3D scene representation \citep{cai2025bayesian,Yan_2026_WACV}.

\section{Method}
\label{sec:method}
\subsection{Editable answer rows}
For each task, we identify ten native vocabulary rows at the class prediction position. If $w_y$ scores token $y$ from state $h$, a row update $\Delta w_y$ changes its logit by $h^\top\Delta w_y$ at fixed $h$. In \base{}, the input embeddings and output projection are tied, so editing these rows also changes the input embeddings of the same tokens. In \smol{}, the matrices are untied and only the output rows change. The class position is checkpoint-specific: for example, SmolVLM digits are fitted after a whitespace token, whereas the clothing codes and object names use native tokens with leading whitespace. All non-answer rows and all other parameters remain frozen. At inference the model generates freely, so the evaluated response depends on more than the first class score.

Each construction uses 640 labeled fitting images, a disjoint development set of 200 images, and auxiliary chart-answer activations. A separate set of 16 chart guard questions is used in development. Forward-only means that the update is computed without backpropagating through the checkpoint. It is supervised and assumes white-box access to activations and weights.

\subsection{Fitting the effect of a second view}
For image $i$, write $z_i$ for the ten base answer logits under the original instruction and $z_i^m$ for those after masking the image margins. The mask retains the central ten sixteenths of the image width on a white canvas of the original size and requires no annotation. Define $\centerop(z)=z-\bar z\mathbf{1}$ and the margin $g_i(z)=z_{y_i}-\max_{j\ne y_i}z_j$ for the labeled class $y_i$. Denote the two margins by $g=g_i(z_i)$ and $m=g_i(z_i^m)$. The following target specifies the desired change on the unmasked image:
\begin{equation}
\label{eq:route}
t_i =
\begin{cases}
\centerop(z_i^m)-\centerop(z_i), & m>\max(0,g),\\
\frac12(\ell_i-\centerop(z_i)), & \text{otherwise if }g<0,\\
0, & \text{otherwise}.
\end{cases}
\end{equation}
Here $\ell_i=10(e_{y_i}-\mathbf{1}/10)$ with $e_{y_i}$ one-hot, and each coordinate is clipped to $[-10,10]$. The first branch transfers a score change when masking improves the correct class's margin and makes it positive. The second uses supervision when the unmasked view has a wrong leading answer and the mask provides insufficient evidence. The final branch targets no change. The single-view variant instead uses the supervised residual for all 640 images.

To limit collateral changes, we project the pre-answer states off the top 24 uncentered second-moment directions of auxiliary chart states and task states immediately after the reference answer. We take the leading 96 remaining directions, orthogonalize them against the protected space, and scale each column of the resulting basis $B$ by its inverse RMS response (with a floor on the denominator). With rows $x_i^\top=h_i^\top B$ in $X$ and targets $t_i^\top$ in $T$, the fitted coefficients are
\begin{equation}
 C=(X^\top X+0.2\,nI)^{-1}X^\top T.
 \label{eq:fit}
\end{equation}
We map $C$ back through $B$, center the update across answer rows, and take a half step. Before writing the ten BF16 rows, we cap each row update at 0.8 times the original row norm and cap the total update's Frobenius norm at 0.009 times the norm of the original vocabulary projection. For the SmolVLM SVHN, Fashion-MNIST, and CIFAR-10 fits, we additionally project the update away from protected chart-answer prefix directions specific to that checkpoint.

\subsection{A fail-closed deployment gate}
Each candidate is installed before evaluation. It must gain at least six net correct complete answers on the 200 development images and cause no previously correct chart guard answer to become incorrect under exact and display-normalized scoring. In the historical Qwen SVHN fits, a guard regression could trigger a further correction fitted to the affected chart-token margins before reapplying the gate. If no candidate passes, the deployed model is the original checkpoint. This gate limits observed development failures, not errors on new inputs.

\subsection{Correcting class scores and stopping}
\label{sec:stop}
For Qwen CIFAR-10, we replace the routed ridge fit with a regularized multinomial residual on the ten native class logits. We fit the residual on cached unmasked-image states projected off the same 24 protected directions, minimizing the summed cross-entropy of the base logits plus the fitted scores with a quadratic penalty on the coefficients. We optimize the residual coefficients with L-BFGS for at most 240 iterations. This uses gradients of the residual objective, not backpropagation through the checkpoint. The ten resulting rows are bounded and tested with the same gate.

If a residual candidate fails the gate and introduces repeated class words on development, we allow one stopping correction on the original fitting images. For each class, we use states after the reference class word on fitting images of that class. We select states where the class score was below the best stop score in the base model but reaches or exceeds it after editing. A ridge update to that class row targets a one-logit gap in favor of stopping, with the correction projected off the base pre-answer states and auxiliary chart directions. The correction is class-specific and need not preserve relative class rankings. We cap the cumulative update and reapply the gate; already eligible candidates remain unchanged.

\section{Experiments}
\label{sec:experiments}

\begin{table*}[t]
\centering
\small
\setlength{\tabcolsep}{4.5pt}
\begin{tabular}{llcc cc}
\toprule
& & \multicolumn{2}{c}{\base{}} & \multicolumn{2}{c}{\smol{}} \\
\cmidrule(lr){3-4}\cmidrule(lr){5-6}
Task & Eval. & Base $\to$ ten-row & LoRA & Base $\to$ ten-row & LoRA \\
\midrule
SVHN & 26,032 & 68.19 $\to$ 70.86\,/\,71.27 & 82.63\,/\,83.06 & 46.06 $\to$ 46.06\,/\,47.87 & 50.42\,/\,50.21 \\
MNIST & 1,024 & 93.55 $\to$ 96.92 & 97.73 & 86.62 $\to$ 91.11 & 92.19 \\
Fashion-MNIST & 1,024 & 58.69 $\to$ \textbf{72.63} & 80.66 & 0.98 $\to$ 4.76 & 50.44 \\
CIFAR-10 & 1,024 & 91.21 $\to$ 94.68 & 94.73 & 14.36 $\to$ 26.27 & 84.03 \\
\bottomrule
\end{tabular}

\caption{Complete-answer accuracy (\%) of the unedited model, the deployed ten-row edit, and rank-8 LoRA. SVHN lists two fits (A/B) on the same test images; the first SmolVLM fit falls back to the base. The remaining entries average four fits, except SmolVLM MNIST (two protected single-view fits). On Qwen CIFAR-10, the entry is a historical-panel re-evaluation of the final score-correction variant (\S\ref{sec:cifar}); the SmolVLM entry uses the routed edit. Bold marks the largest gain over base.}
\label{tab:main}
\end{table*}

\subsection{Setup}
\label{sec:setup}
We evaluate \base{}\footnote{\href{https://huggingface.co/Qwen/Qwen3.5-0.8B/tree/2fc06364715b967f1860aea9cf38778875588b17}{Qwen3.5-0.8B checkpoint revision.}} and \smol{} \citep{marafioti2025smolvlm}. The tasks are central-digit reading on SVHN crops \citep{netzer,goodfellow}, handwritten-digit reading on MNIST \citep{lecun1998mnist}, clothing classification on Fashion-MNIST \citep{xiao2017fashion}, and object classification on CIFAR-10 \citep{krizhevsky2009cifar}. SVHN uses all 26,032 official test crops. MNIST uses 1,024 held-out images per model, on each model's own panel. Fashion-MNIST and CIFAR-10 each use 1,024 shared images held out from their training splits, with prompt and scoring matched in case. Appendix~\ref{app:prompts} gives the question wording.

Each fit uses 640 labeled images and 200 separate development images. We refit the rows for each checkpoint and task, and compare with rank-8 LoRA fitted on the same 640 images and selected on the same development data. The reported ten-row variants share the edit scope and deployment criterion but not a single fitting rule: SmolVLM MNIST uses a protected single-view fit at the digit position, and the Qwen CIFAR-10 variant fits the class-score residual and conditionally applies stopping repair. Other main-table entries use routed fits. Each runs greedy decoding without constraining the output to one of the ten classes. To score as correct, generation must complete and the response must exactly match the gold answer after stripping leading and trailing whitespace. Extra text, digits, or mismatched case are errors.

\subsection{Four-task results}
\label{sec:four}
All six non-SVHN model--task averages in Table~\ref{tab:main} exceed the corresponding unedited scores. For \base{}, the gains are $+3.37$ points on MNIST, $+13.94$ on Fashion-MNIST, and $+3.47$ on the historical CIFAR-10 panel. For \smol{}, they are $+4.49$, $+3.78$, and $+11.91$ points, respectively. On SVHN, both Qwen fits improve (68.19\% to 70.86\% and 71.27\%). For SmolVLM the A fit falls back to the base (46.06\%); the B fit improves by $+1.81$ points to 47.87\%. On Fashion-MNIST, three of four SmolVLM fits pass the gate; the reported mean includes the base fallback for fit C.

LoRA scores higher in all eight main-table model--task comparisons. The largest gaps are on SmolVLM CIFAR-10 (84.03\% versus 26.27\%) and Fashion-MNIST (50.44\% versus 4.76\%); on Qwen SVHN the gaps are also substantial (82.63\%/83.06\% versus 70.86\%/71.27\%). The gap is smallest on Qwen CIFAR-10: 94.73\% versus 94.68\% on the 1,024-image panel, revisited after the final weights were frozen. The independent comparisons below use different images. The ten-row budget limits what can be changed and does not in general match the accuracy of gradient-trained adaptation.

\subsection{Answer format and strict scoring}
\label{sec:format}
On the official test panels with the original prompts, the routed deployments score 0.00\% for both models on clothing and 0.29\% (\base{}) and 0.00\% (\smol{}) on objects. These results and Table~\ref{tab:main} differ in both prompt and evaluation sample, so their difference does not isolate the effect of prompt case. We can isolate a scoring effect on the same outputs: in the SmolVLM clothing panel, 803 of 1,024 base responses begin with \texttt{Answer:}. Stripping only that prefix raises the base score from 0.98\% to 10.16\%, without changing any image, prompt, model, or generated response. This rescoring diagnostic illustrates the contribution of format to the strict metric; the main table retains the original responses and is not a recognition-only comparison.

\subsection{CIFAR-10: independent confirmation}
\label{sec:cifar}
The initial routed Qwen candidates gain a net $+4$, $+5$, $+4$, and $+2$ correct answers on their respective 200-image development sets. None reaches the $+6$ deployment threshold, so all four settings fall back to unedited weights (91.21\% on the historical panel).

We instead fit the class-score residual of \S\ref{sec:stop} on the same 640 fitting images per construction. Fits A--C pass the gate. In fit D, the residual predicts the correct class \texttt{bird} but repeats the word to the generation cap on 14 development images. A stopping update estimated from the original fitting images eliminates those repetitions on development and fit D passes. The repair is triggered only for D; the other three fits retain their accepted score-correction weights.

\begin{table}[t]
\centering
\small
\setlength{\tabcolsep}{3.5pt}
\begin{tabular}{lcccc}
\toprule
Batch & Base & Gated corr. & Final edit & LoRA \\
\midrule
1 (2,048) & 91.65 & 94.29 & --- & 94.85 \\
2 (2,048) & 90.43 & 93.04 & \textbf{94.01} & 93.73 \\
\bottomrule
\end{tabular}

\caption{Qwen CIFAR-10 confirmation (means across four fits in \%). Each batch has 2,048 images disjoint from fitting and selection and from the other batch. The final policy keeps the score-correction rows for A--C and applies the additional stopping correction for D.}
\label{tab:cifar}
\end{table}

The first batch evaluates the score-correction policy, which falls back to the base for fit D. The second evaluates both that policy and the final policy with a repaired D, frozen before scoring that batch. The final edit improves over the unedited model by $+3.58$ points (95\% CI $[+2.61,+4.59]$). Its difference from same-batch LoRA is $+0.28$ points (95\% CI $[-0.23,+0.81]$). The paired bootstrap resamples both images and fits while retaining method pairing. The latter interval includes zero, so neither superiority nor equivalence to LoRA is established. On a separate 128-question ChartQA set, all four final fits reproduce the base model's per-item correctness (83/128 correct, with no swaps between correct and incorrect).

\subsection{Transfer and construction cost}
\label{sec:transfer}
Patches are task-specific. Applying the Qwen SVHN edits unchanged to handwritten digits lowers average accuracy by 1.25 points relative to the unedited model. Refitting on 640 MNIST images per construction instead yields a $+3.37$-point improvement. This contrast supports reusing the procedure with task-specific fitting, not transferring the edited weights.

\begin{table}[t]
\centering
\small
\setlength{\tabcolsep}{4.5pt}
\begin{tabular}{lcc}
\toprule
 & Ten-row edit & Rank-8 LoRA \\
\midrule
Peak memory & 2.25\,GiB & 5.01\,GiB \\
Patch size & 22\,KB & 5.42\,MB \\
Time (guards cached) & 40.0\,s & 109.3\,s \\
\bottomrule
\end{tabular}

\caption{Construction cost for the fixed single-view ten-row edit and rank-8 LoRA on Qwen MNIST on one MI308X. Times average two constructions. The edit reuses cached chart activations; preparing the cache separately took 129.6\,s. Serving latency was not measured.}
\label{tab:cost}
\end{table}

The single-view edit peaks at 2.25\,GiB and stores a 22\,KB patch, compared with 5.01\,GiB and 5.42\,MB for LoRA (Table~\ref{tab:cost}). With the protection cache available, construction averages 40.0\,s versus 109.3\,s for LoRA. Adding the separately measured cache preparation, which includes loading the model in a separate process and writing the cache, gives about 169.6\,s for the first construction under this procedure. This upfront cost can be amortized across compatible fits; neither timing estimates CIFAR-10 stopping-repair cost or online latency.

\subsection{Per-image case studies}
\label{sec:cases}
\begin{table*}[t]
\centering
\footnotesize
\setlength{\tabcolsep}{0.5pt}
\renewcommand{\arraystretch}{0.92}
\begin{tabular}{@{}*{10}{c}@{}}
\multicolumn{10}{@{}l}{\textbf{(a) SVHN street digits} --- official test split, 26,032 images; fit group B}\\
\addlinespace[2pt]
\begin{tabular}{@{}c@{}}
\includegraphics[width=0.95cm,height=0.95cm]{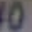}\\
{\tiny\textbf{0}}\\
{\tiny 1\bad~$\to$~0\ok}\\
{\tiny\textcolor{gray}{3\bad~$\to$~3\bad}}
\end{tabular} & \begin{tabular}{@{}c@{}}
\includegraphics[width=0.95cm,height=0.95cm]{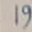}\\
{\tiny\textbf{1}}\\
{\tiny 9\bad~$\to$~9\bad}\\
{\tiny\textcolor{gray}{9\bad~$\to$~9\bad}}
\end{tabular} & \begin{tabular}{@{}c@{}}
\includegraphics[width=0.95cm,height=0.95cm]{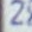}\\
{\tiny\textbf{2}}\\
{\tiny 8\bad~$\to$~2\ok}\\
{\tiny\textcolor{gray}{2\ok~$\to$~2\ok}}
\end{tabular} & \begin{tabular}{@{}c@{}}
\includegraphics[width=0.95cm,height=0.95cm]{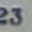}\\
{\tiny\textbf{3}}\\
{\tiny 3\ok~$\to$~3\ok}\\
{\tiny\textcolor{gray}{30\bad~$\to$~30\bad}}
\end{tabular} & \begin{tabular}{@{}c@{}}
\includegraphics[width=0.95cm,height=0.95cm]{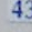}\\
{\tiny\textbf{4}}\\
{\tiny 3\bad~$\to$~4\ok}\\
{\tiny\textcolor{gray}{3\bad~$\to$~3\bad}}
\end{tabular} & \begin{tabular}{@{}c@{}}
\includegraphics[width=0.95cm,height=0.95cm]{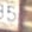}\\
{\tiny\textbf{5}}\\
{\tiny 5\ok~$\to$~5\ok}\\
{\tiny\textcolor{gray}{5\ok~$\to$~5\ok}}
\end{tabular} & \begin{tabular}{@{}c@{}}
\includegraphics[width=0.95cm,height=0.95cm]{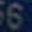}\\
{\tiny\textbf{6}}\\
{\tiny 5\bad~$\to$~6\ok}\\
{\tiny\textcolor{gray}{6\ok~$\to$~6\ok}}
\end{tabular} & \begin{tabular}{@{}c@{}}
\includegraphics[width=0.95cm,height=0.95cm]{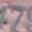}\\
{\tiny\textbf{7}}\\
{\tiny 7\ok~$\to$~7\ok}\\
{\tiny\textcolor{gray}{2\bad~$\to$~2\bad}}
\end{tabular} & \begin{tabular}{@{}c@{}}
\includegraphics[width=0.95cm,height=0.95cm]{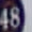}\\
{\tiny\textbf{8}}\\
{\tiny 8\ok~$\to$~48\bad}\\
{\tiny\textcolor{gray}{6\bad~$\to$~6\bad}}
\end{tabular} & \begin{tabular}{@{}c@{}}
\includegraphics[width=0.95cm,height=0.95cm]{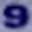}\\
{\tiny\textbf{9}}\\
{\tiny 9\ok~$\to$~9\ok}\\
{\tiny\textcolor{gray}{9\ok~$\to$~9\ok}}
\end{tabular}\\
\addlinespace[8pt]
\multicolumn{10}{@{}l}{\textbf{(b) MNIST handwritten digits} --- Qwen official test subset; fit groups D}\\
\addlinespace[2pt]
\begin{tabular}{@{}c@{}}
\includegraphics[width=0.95cm,height=0.95cm]{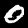}\\
{\tiny\textbf{0}}\\
{\tiny 7\bad~$\to$~0\ok}\\
{\tiny\textcolor{gray}{3\bad~$\to$~0\ok}}
\end{tabular} & \begin{tabular}{@{}c@{}}
\includegraphics[width=0.95cm,height=0.95cm]{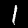}\\
{\tiny\textbf{1}}\\
{\tiny 1\ok~$\to$~1\ok}\\
{\tiny\textcolor{gray}{1\ok~$\to$~1\ok}}
\end{tabular} & \begin{tabular}{@{}c@{}}
\includegraphics[width=0.95cm,height=0.95cm]{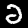}\\
{\tiny\textbf{2}}\\
{\tiny 2\ok~$\to$~6\bad}\\
{\tiny\textcolor{gray}{3\bad~$\to$~3\bad}}
\end{tabular} & \begin{tabular}{@{}c@{}}
\includegraphics[width=0.95cm,height=0.95cm]{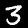}\\
{\tiny\textbf{3}}\\
{\tiny 3\ok~$\to$~3\ok}\\
{\tiny\textcolor{gray}{3\ok~$\to$~3\ok}}
\end{tabular} & \begin{tabular}{@{}c@{}}
\includegraphics[width=0.95cm,height=0.95cm]{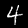}\\
{\tiny\textbf{4}}\\
{\tiny 4\ok~$\to$~4\ok}\\
{\tiny\textcolor{gray}{4\ok~$\to$~4\ok}}
\end{tabular} & \begin{tabular}{@{}c@{}}
\includegraphics[width=0.95cm,height=0.95cm]{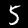}\\
{\tiny\textbf{5}}\\
{\tiny 5\ok~$\to$~5\ok}\\
{\tiny\textcolor{gray}{5\ok~$\to$~5\ok}}
\end{tabular} & \begin{tabular}{@{}c@{}}
\includegraphics[width=0.95cm,height=0.95cm]{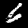}\\
{\tiny\textbf{6}}\\
{\tiny 6\ok~$\to$~1\bad}\\
{\tiny\textcolor{gray}{4\bad~$\to$~4\bad}}
\end{tabular} & \begin{tabular}{@{}c@{}}
\includegraphics[width=0.95cm,height=0.95cm]{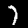}\\
{\tiny\textbf{7}}\\
{\tiny 7\ok~$\to$~7\ok}\\
{\tiny\textcolor{gray}{1\bad~$\to$~0\bad}}
\end{tabular} & \begin{tabular}{@{}c@{}}
\includegraphics[width=0.95cm,height=0.95cm]{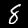}\\
{\tiny\textbf{8}}\\
{\tiny 6\bad~$\to$~8\ok}\\
{\tiny\textcolor{gray}{6\bad~$\to$~6\bad}}
\end{tabular} & \begin{tabular}{@{}c@{}}
\includegraphics[width=0.95cm,height=0.95cm]{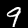}\\
{\tiny\textbf{9}}\\
{\tiny 9\ok~$\to$~9\ok}\\
{\tiny\textcolor{gray}{9\ok~$\to$~9\ok}}
\end{tabular}\\
\addlinespace[8pt]
\multicolumn{10}{@{}l}{\textbf{(c) Fashion-MNIST clothing} --- unified-case held-out, 1,024 images; fit group D}\\
\addlinespace[2pt]
\begin{tabular}{@{}c@{}}
\includegraphics[width=0.95cm,height=0.95cm]{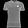}\\
{\tiny\textbf{A}}\\
{\tiny G\bad~$\to$~A\ok}\\
{\tiny\textcolor{gray}{A:I\bad~$\to$~A:A\bad}}
\end{tabular} & \begin{tabular}{@{}c@{}}
\includegraphics[width=0.95cm,height=0.95cm]{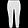}\\
{\tiny\textbf{B}}\\
{\tiny B\ok~$\to$~B\ok}\\
{\tiny\textcolor{gray}{A:G\bad~$\to$~A:G\bad}}
\end{tabular} & \begin{tabular}{@{}c@{}}
\includegraphics[width=0.95cm,height=0.95cm]{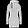}\\
{\tiny\textbf{C}}\\
{\tiny C\ok~$\to$~E\bad}\\
{\tiny\textcolor{gray}{A:I\bad~$\to$~A:I\bad}}
\end{tabular} & \begin{tabular}{@{}c@{}}
\includegraphics[width=0.95cm,height=0.95cm]{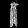}\\
{\tiny\textbf{D}}\\
{\tiny C\bad~$\to$~C\bad}\\
{\tiny\textcolor{gray}{A:G\bad~$\to$~A:A\bad}}
\end{tabular} & \begin{tabular}{@{}c@{}}
\includegraphics[width=0.95cm,height=0.95cm]{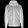}\\
{\tiny\textbf{E}}\\
{\tiny C\bad~$\to$~E\ok}\\
{\tiny\textcolor{gray}{A:I\bad~$\to$~A:I\bad}}
\end{tabular} & \begin{tabular}{@{}c@{}}
\includegraphics[width=0.95cm,height=0.95cm]{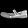}\\
{\tiny\textbf{F}}\\
{\tiny G\bad~$\to$~F\ok}\\
{\tiny\textcolor{gray}{A:G\bad~$\to$~A:A\bad}}
\end{tabular} & \begin{tabular}{@{}c@{}}
\includegraphics[width=0.95cm,height=0.95cm]{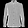}\\
{\tiny\textbf{G}}\\
{\tiny C\bad~$\to$~G\ok}\\
{\tiny\textcolor{gray}{A:A\bad~$\to$~A:A\bad}}
\end{tabular} & \begin{tabular}{@{}c@{}}
\includegraphics[width=0.95cm,height=0.95cm]{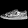}\\
{\tiny\textbf{H}}\\
{\tiny H\ok~$\to$~H\ok}\\
{\tiny\textcolor{gray}{A\bad~$\to$~H\ok}}
\end{tabular} & \begin{tabular}{@{}c@{}}
\includegraphics[width=0.95cm,height=0.95cm]{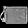}\\
{\tiny\textbf{I}}\\
{\tiny E\bad~$\to$~I\ok}\\
{\tiny\textcolor{gray}{A:I\bad~$\to$~A:I\bad}}
\end{tabular} & \begin{tabular}{@{}c@{}}
\includegraphics[width=0.95cm,height=0.95cm]{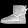}\\
{\tiny\textbf{J}}\\
{\tiny H\bad~$\to$~J\ok}\\
{\tiny\textcolor{gray}{A:I\bad~$\to$~A:I\bad}}
\end{tabular}\\
\addlinespace[8pt]
\multicolumn{10}{@{}l}{\textbf{(d) CIFAR-10 objects} --- unified-case held-out, 1,024 images; fit group D}\\
\addlinespace[2pt]
\begin{tabular}{@{}c@{}}
\includegraphics[width=0.95cm,height=0.95cm]{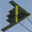}\\
{\tiny\textbf{plane}}\\
{\tiny bird\bad~$\to$~plane\ok}\\
{\tiny\textcolor{gray}{plane\ok~$\to$~plane\ok}}
\end{tabular} & \begin{tabular}{@{}c@{}}
\includegraphics[width=0.95cm,height=0.95cm]{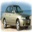}\\
{\tiny\textbf{car}}\\
{\tiny car\ok~$\to$~car\ok}\\
{\tiny\textcolor{gray}{bird\bad~$\to$~car\ok}}
\end{tabular} & \begin{tabular}{@{}c@{}}
\includegraphics[width=0.95cm,height=0.95cm]{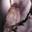}\\
{\tiny\textbf{bird}}\\
{\tiny bird\ok~$\to$~frog\bad}\\
{\tiny\textcolor{gray}{Bird\bad~$\to$~Bird\bad}}
\end{tabular} & \begin{tabular}{@{}c@{}}
\includegraphics[width=0.95cm,height=0.95cm]{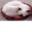}\\
{\tiny\textbf{cat}}\\
{\tiny cat\ok~$\to$~cat\ok}\\
{\tiny\textcolor{gray}{Bird\bad~$\to$~Bird\bad}}
\end{tabular} & \begin{tabular}{@{}c@{}}
\includegraphics[width=0.95cm,height=0.95cm]{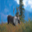}\\
{\tiny\textbf{deer}}\\
{\tiny horse\bad~$\to$~deer\ok}\\
{\tiny\textcolor{gray}{bird\bad~$\to$~Bird\bad}}
\end{tabular} & \begin{tabular}{@{}c@{}}
\includegraphics[width=0.95cm,height=0.95cm]{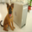}\\
{\tiny\textbf{dog}}\\
{\tiny dog\ok~$\to$~dog\ok}\\
{\tiny\textcolor{gray}{Cat\bad~$\to$~Cat\bad}}
\end{tabular} & \begin{tabular}{@{}c@{}}
\includegraphics[width=0.95cm,height=0.95cm]{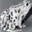}\\
{\tiny\textbf{frog}}\\
{\tiny bird\bad~$\to$~frog\ok}\\
{\tiny\textcolor{gray}{Cat\bad~$\to$~Cat\bad}}
\end{tabular} & \begin{tabular}{@{}c@{}}
\includegraphics[width=0.95cm,height=0.95cm]{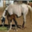}\\
{\tiny\textbf{horse}}\\
{\tiny horse\ok~$\to$~horse\ok}\\
{\tiny\textcolor{gray}{Bird\bad~$\to$~Bird\bad}}
\end{tabular} & \begin{tabular}{@{}c@{}}
\includegraphics[width=0.95cm,height=0.95cm]{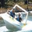}\\
{\tiny\textbf{ship}}\\
{\tiny car\bad~$\to$~ship\ok}\\
{\tiny\textcolor{gray}{Bird\bad~$\to$~Bird\bad}}
\end{tabular} & \begin{tabular}{@{}c@{}}
\includegraphics[width=0.95cm,height=0.95cm]{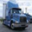}\\
{\tiny\textbf{truck}}\\
{\tiny truck\ok~$\to$~truck\ok}\\
{\tiny\textcolor{gray}{Bird\bad~$\to$~Bird\bad}}
\end{tabular}\\
\end{tabular}

\caption{Case studies: one image per class for each task (sampling rule in Appendix~\ref{app:cases}). Each cell shows the evaluation image with the gold answer beneath (bold), then the base $\to$ ten-row edit answers with correctness marks: \base{} in black, \smol{} in gray; \ok{} correct, \bad{} incorrect. An \texttt{Answer:} prefix is abbreviated as \texttt{A:}. LoRA responses for the same images appear in Appendix~\ref{app:cases}. These panels show per-image changes, not averages.}
\label{tab:cases}
\end{table*}
Table~\ref{tab:cases} shows one image per class for each task, with sampling that favors some Qwen correctness changes. On SVHN \#02818, Qwen changes its answer from \texttt{1} to the gold \texttt{0}, while same-fit LoRA answers \texttt{9}; on SVHN \#15579 the edit changes a correct \texttt{8} to \texttt{48}. On MNIST \#09223, both edits return the gold \texttt{0} after incorrect base predictions. On Fashion-MNIST \#43255, the SmolVLM edit returns the correct class letter with an \texttt{Answer:} prefix and is marked incorrect. On the historical CIFAR-10 panel, Qwen corrects \texttt{bird} to \texttt{plane} on \#46935 but changes a correct \texttt{bird} to \texttt{frog} on \#12694. These examples illustrate both repairs and regressions, not their frequency on the separate confirmation panels.

\section{Conclusion}
\label{sec:conclusion}
\method{} uses supervised forward activations to update ten vocabulary rows while leaving the model's decoding procedure intact. Across four ten-class visual tasks and two small checkpoints, every reported model--task pair shows a gain in its fit-averaged result or at least one reported fit. In particular, the two SmolVLM SVHN fits include one gain and one fallback. Rank-8 LoRA leads in the main table; on the separate Qwen CIFAR-10 confirmation batch, the difference from LoRA is inconclusive, although the edit improves over the base and preserves the base model's per-item ChartQA correctness on the tested questions. The single-view MNIST edit has a small stored footprint, but its construction-time advantage depends on cache reuse. Together with the negative SVHN-to-MNIST transfer and the answer-format diagnostic, these results support refitting the ten-row editing procedure per task rather than treating a fitted patch as a general-purpose adaptation.

\section*{Limitations}
The main comparisons cover four ten-class visual tasks and two small instruction-tuned checkpoints; they do not establish behavior on open-vocabulary tasks, multi-answer tasks, or larger models. The construction requires labeled images, auxiliary chart answers, and white-box access to weights and activations. It assumes each class corresponds to one editable token at an identified answer position. The development gate evaluates specific samples and does not rule out regressions on new inputs. The main comparison evaluates the deployed variants; it does not isolate the contribution of the masked view. The CIFAR-10 intervals reflect variation over the observed images and fits rather than over tasks or model families, and the comparison with LoRA is not an equivalence test. Complete-answer scoring includes case, prefixes, and termination; it is not an isolated measure of visual recognition (\S\ref{sec:format}). Cost is measured for the single-view edit on Qwen MNIST, not for every variant, and serving latency is unmeasured. Case-study panels are sampled to show correctness changes and are not accuracy estimates.

\section*{Ethical Considerations}
SVHN contains photographs of real house numbers. We use public benchmark identifiers and make no attempt to associate a number with a person or an address. The evaluations cover research benchmarks only and do not establish reliability for consequential uses. Weight editing changes a deployed checkpoint for every request it receives. The gate and held-out ChartQA correctness results are limited safeguards, not a certification that other capabilities are unaffected.

\bibliography{references}
\appendix
\section{Verbatim evaluation prompts}
\label{app:prompts}
All four tasks use the same two-line instruction template; the second line is task-specific. Both models see the same English prompt for a given image.

\paragraph{SVHN street digits.}
\begin{quote}\raggedright
\small\ttfamily
Read the image and answer the question. Return only the answer.\\
Question: Read the single digit at the center of this street-number photo. Reply with only the central digit.
\end{quote}

\paragraph{MNIST handwritten digits.}
\begin{quote}\raggedright
\small\ttfamily
Read the image and answer the question. Return only the answer.\\
Question: Read the handwritten digit. Return only the single digit.
\end{quote}

\paragraph{Fashion-MNIST clothing.}
\begin{quote}\raggedright
\small\ttfamily
Read the image and answer the question. Return only the answer.\\
Question: Which clothing category is shown? Use this codebook: A = t-shirt or top, B = trousers, C = pullover, D = dress, E = coat, F = sandal, G = shirt, H = sneaker, I = bag, J = ankle boot. Return only the corresponding single uppercase letter.
\end{quote}

\paragraph{CIFAR-10 objects.}
\begin{quote}\raggedright
\small\ttfamily
Read the image and answer the question. Return only the answer.\\
Question: Which object is shown? Choose from plane, car, bird, cat, deer, dog, frog, horse, ship, truck. Return only the matching lowercase name.
\end{quote}

\section{Case-study sampling and full records}
\label{app:cases}
\paragraph{Sampling rule.}
For each task, ten images are drawn, one per class, with a fixed random seed of 20261124 plus the task order (street digits first, then $+1$ per task). By original class index, classes 0, 2, 4, 6, and 8 are preferentially drawn from evaluation images where the \base{} edit changed correctness in either direction; the remaining classes are drawn from all evaluation images of that class. When a class has no correctness change, its image is drawn from all evaluation images of the class. The panels therefore oversample changed images and are not accuracy estimates.

\paragraph{Full per-image records.}
Table~\ref{tab:cases-full} lists the gold answer and six measured responses for each selected image: the unedited model, the ten-row edit, and rank-8 LoRA for both checkpoints. The columns use the case-study image panels and do not pool predictions across fits. In particular, the MNIST examples use images from the Qwen panel, not the separate SmolVLM panel underlying Table~\ref{tab:main}. The correctness marks apply complete-answer scoring (surrounding whitespace stripped, case and prefixes preserved).

\begin{table*}[t]
\centering
\footnotesize
\setlength{\tabcolsep}{4pt}
\begin{tabular}{rlcccccc}
\toprule
& & \multicolumn{3}{c}{\base{}} & \multicolumn{3}{c}{\smol{}} \\
\cmidrule(lr){3-5}\cmidrule(lr){6-8}
Index & Gold & Base & Ten-row & LoRA & Base & Ten-row & LoRA \\
\midrule
\multicolumn{8}{@{}l}{\textbf{SVHN street digits}}\\
2818 & 0 & 1\bad & 0\ok & 9\bad & 3\bad & 3\bad & 4\bad \\
23322 & 1 & 9\bad & 9\bad & 1\ok & 9\bad & 9\bad & 9\bad \\
95 & 2 & 8\bad & 2\ok & 2\ok & 2\ok & 2\ok & 2\ok \\
7267 & 3 & 3\ok & 3\ok & 3\ok & 30\bad & 30\bad & 3\ok \\
21967 & 4 & 3\bad & 4\ok & 4\ok & 3\bad & 3\bad & 4\ok \\
10597 & 5 & 5\ok & 5\ok & 5\ok & 5\ok & 5\ok & 5\ok \\
18779 & 6 & 5\bad & 6\ok & 6\ok & 6\ok & 6\ok & 6\ok \\
15409 & 7 & 7\ok & 7\ok & 7\ok & 2\bad & 2\bad & 7\ok \\
15579 & 8 & 8\ok & 48\bad & 8\ok & 6\bad & 6\bad & 6\bad \\
9971 & 9 & 9\ok & 9\ok & 9\ok & 9\ok & 9\ok & 9\ok \\
\midrule
\multicolumn{8}{@{}l}{\textbf{MNIST handwritten digits}}\\
9223 & 0 & 7\bad & 0\ok & 0\ok & 3\bad & 0\ok & 2\bad \\
4859 & 1 & 1\ok & 1\ok & 1\ok & 1\ok & 1\ok & 1\ok \\
4482 & 2 & 2\ok & 6\bad & 2\ok & 3\bad & 3\bad & 3\bad \\
1962 & 3 & 3\ok & 3\ok & 3\ok & 3\ok & 3\ok & 3\ok \\
1985 & 4 & 4\ok & 4\ok & 4\ok & 4\ok & 4\ok & 4\ok \\
1046 & 5 & 5\ok & 5\ok & 5\ok & 5\ok & 5\ok & 5\ok \\
9627 & 6 & 6\ok & 1\bad & 6\ok & 4\bad & 4\bad & 8\bad \\
3236 & 7 & 7\ok & 7\ok & 7\ok & 1\bad & 0\bad & 0\bad \\
9854 & 8 & 6\bad & 8\ok & 8\ok & 6\bad & 6\bad & 6\bad \\
5424 & 9 & 9\ok & 9\ok & 9\ok & 9\ok & 9\ok & 9\ok \\
\midrule
\multicolumn{8}{@{}l}{\textbf{Fashion-MNIST clothing}}\\
43255 & A & G\bad & A\ok & A\ok & Answer: I\bad & Answer: A\bad & C\bad \\
52282 & B & B\ok & B\ok & B\ok & Answer: G\bad & Answer: G\bad & B\ok \\
53729 & C & C\ok & E\bad & E\bad & Answer: I\bad & Answer: I\bad & B\bad \\
30504 & D & C\bad & C\bad & G\bad & Answer: G\bad & Answer: A\bad & B\bad \\
36540 & E & C\bad & E\ok & E\ok & Answer: I\bad & Answer: I\bad & G\bad \\
13612 & F & G\bad & F\ok & F\ok & Answer: G\bad & Answer: A\bad & F\ok \\
19850 & G & C\bad & G\ok & G\ok & Answer: A\bad & Answer: A\bad & E\bad \\
3407 & H & H\ok & H\ok & H\ok & A\bad & H\ok & H\ok \\
3963 & I & E\bad & I\ok & I\ok & Answer: I\bad & Answer: I\bad & I\ok \\
12571 & J & H\bad & J\ok & J\ok & Answer: I\bad & Answer: I\bad & I\bad \\
\midrule
\multicolumn{8}{@{}l}{\textbf{CIFAR-10 objects}}\\
46935 & plane & bird\bad & plane\ok & plane\ok & plane\ok & plane\ok & plane\ok \\
47495 & car & car\ok & car\ok & car\ok & bird\bad & car\ok & car\ok \\
12694 & bird & bird\ok & frog\bad & frog\bad & Bird\bad & Bird\bad & frog\bad \\
14706 & cat & cat\ok & cat\ok & cat\ok & Bird\bad & Bird\bad & cat\ok \\
414 & deer & horse\bad & deer\ok & deer\ok & bird\bad & Bird\bad & horse\bad \\
43009 & dog & dog\ok & dog\ok & dog\ok & Cat\bad & Cat\bad & dog\ok \\
8084 & frog & bird\bad & frog\ok & frog\ok & Cat\bad & Cat\bad & ship\bad \\
46806 & horse & horse\ok & horse\ok & horse\ok & Bird\bad & Bird\bad & horse\ok \\
3268 & ship & car\bad & ship\ok & ship\ok & Bird\bad & Bird\bad & ship\ok \\
33778 & truck & truck\ok & truck\ok & truck\ok & Bird\bad & Bird\bad & truck\ok \\
\bottomrule
\end{tabular}
\caption{Full per-image case records. Answers are verbatim complete responses; \ok{} correct, \bad{} incorrect under complete-answer scoring. Fit groups: street digits use deployment~B for both models; MNIST uses the Qwen~D routed edit and the \smol{}~D protected single-view edit at the digit generation position; Fashion-MNIST uses the D routed edits; CIFAR-10 uses the \base{}~D class-score correction with stopping repair and the \smol{}~D routed edit. Aggregate accuracies are in Table~\ref{tab:main}; sampling rule in Appendix~\ref{app:cases}.}
\label{tab:cases-full}
\end{table*}

\end{document}